\documentclass{IEEEoj}
\usepackage{cite}
\usepackage{booktabs}
\usepackage{comment}
\usepackage[caption=false,font=footnotesize]{subfig}
\usepackage{amsmath,amssymb,amsfonts}
\usepackage{algorithmic}
\usepackage{graphicx,color}
\usepackage{textcomp}
\def\BibTeX{{\rm B\kern-.05em{\sc i\kern-.025em b}\kern-.08em
    T\kern-.1667em\lower.7ex\hbox{E}\kern-.125emX}}
\AtBeginDocument{\definecolor{ojcolor}{cmyk}{0.93,0.59,0.15,0.02}}
\def\OJlogo{\vspace{-14pt}\includegraphics[height=28pt]{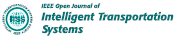}}
\begin{document}

\title{Policy-Conditioned Future-Failure Monitoring for Learned Driving Policies in Vulnerable Road User Interactions}

\author{WILLAMS DE LIMA COSTA,
JOÃO MARCELO XAVIER NATÁRIO TEIXEIRA,
AND VERONICA TEICHRIEB}

\affil{Voxar Labs, Center for Informatics, Federal University of Pernambuco, Recife, PE, Brazil}

\corresp{CORRESPONDING AUTHOR: Willams de Lima Costa (e-mail: wlc2@cin.ufpe.br).}

\markboth{Policy-Conditioned Future-Failure Monitoring for Learned Driving Policies in Vulnerable Road User Interactions}
{Costa \textit{et al.}}

\newcommand{\todo}[1]{\textcolor{red}{TODO: #1}}

\begin{abstract}
Learned driving policies can produce different outcomes in the same vulnerable-road-user (VRU) scenario, yet scenario-based safety analysis often treats risk as a property of the scenario alone or characterizes it using distance and time-to-collision (TTC) measures. This paper presents an offline analysis of policy-conditioned short-horizon failure monitoring in ScenarioNet VRU interactions. We generate two primary 30-step outcome labels from policy rollouts: failure, defined as crash or out-of-road occurrence, and crash. We then evaluate whether current-step context identifies these outcomes more effectively than fixed surrogate-safety rules and a learned Distance/TTC monitor. Relative to the learned Distance/TTC baseline, the full-context monitor improves area under the precision--recall curve by 0.2545 for failure and 0.2407 for crash. At a validation-selected alert budget of 20\%, recall improves by 0.2547 and 0.2809, respectively. Cross-policy analysis further shows that a reference-conditioned behavior-cloning policy and a standard behavior-cloning policy produce different scenario-level labels, with label-change rates of 46.5\% for failure and 30.5\% for crash. A separate braking diagnostic reduces arrival and route completion, showing that offline monitoring does not by itself define an effective control response. These results support policy-conditioned short-horizon monitoring as an evaluation tool for learned driving policies in scenario-based simulation.
\end{abstract}


\maketitle

\begingroup
\renewcommand\thefootnote{}%
\footnotetext{This work has been submitted to the IEEE for possible publication. Copyright may be transferred without notice, after which this version may no longer be accessible.}%
\addtocounter{footnote}{-1}%
\endgroup

\section{Introduction}
\label{sec:introduction}

\IEEEPARstart{A}{utonomous} driving policies are increasingly evaluated in scenario-based simulation, where repeatable traffic interactions and safety-critical events can be examined before deployment. This is particularly important in interactions with vulnerable road users (VRUs), such as pedestrians and cyclists. Platforms including MetaDrive and ScenarioNet provide controlled environments for evaluating learned policies across diverse traffic scenarios~\cite{li2022metadrive,li2023scenarionet}. However, conventional episode-level measures such as arrival rate, crash rate, and route completion reveal whether a rollout succeeded or failed, but provide limited information about when the outcome became predictable from the preceding context.

\begin{figure*}[t!]
\centering
\includegraphics[width=\linewidth]{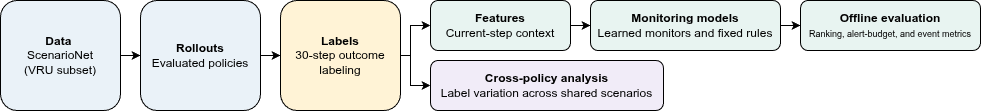}
\caption{Policy-conditioned short-horizon monitoring framework. ScenarioNet VRU scenarios are rolled out under the evaluated policies, and 30-step outcome labels are generated from the resulting trajectories. The labels support two analyses: current-step features are used to train and evaluate offline monitors, while shared scenarios are compared across policies to measure policy-conditioned label variation.}
\label{fig:pipeline_policy_conditioned_monitoring}
\end{figure*}

A related limitation is that scenario risk is often treated as fixed. In practice, the same interaction may produce different outcomes under different driving policies. A policy that closely follows a reference trajectory and a weaker learned policy may approach the same VRU interaction differently, leading to different crash or failure outcomes. Risk labels generated from rollouts should therefore be associated with the \emph{scenario--policy pair}, rather than with the scenario alone.

Surrogate safety measures such as distance, time-to-collision (TTC), and post-encroachment time remain important tools for characterizing traffic conflicts. Their interpretability and simplicity make them strong baselines for monitoring. Nevertheless, proximity and TTC do not necessarily capture all factors associated with a policy's subsequent failure. A useful empirical question is therefore whether broader current context improves short-horizon failure monitoring beyond a learned model that already calibrates Distance/TTC features to rollout outcomes.

This paper studies offline, policy-conditioned short-horizon failure monitoring in ScenarioNet VRU interaction scenarios. We generate 30-step failure and crash labels from policy rollouts and evaluate whether they can be identified from the current-step context. The central hypothesis is that these outcomes depend jointly on the scenario and the evaluated policy, and that their prediction can benefit from contextual information beyond calibrated Distance/TTC features.

The paper makes three contributions:

\begin{enumerate}
    \item \textbf{Policy-conditioned short-horizon outcome labeling.}
    We formulate failure monitoring at the level of scenario--policy rollouts and define two primary 30-step labels: failure, indicating a crash or out-of-road occurrence within the monitoring window, and crash, indicating a crash within the same window.

    \item \textbf{Evaluation beyond learned Distance/TTC features.}
    We compare a full-context monitor with fixed surrogate-safety rules, a learned Distance/TTC monitor, and feature ablations that remove explicit VRU distance and TTC information. This design tests whether the broader current context provides predictive information beyond that of calibrated surrogate features.

    \item \textbf{Operating-point, uncertainty, and cross-policy analysis.}
    We evaluate the monitors using ranking and thresholded metrics, matched alert budgets, scenario-level bootstrap resampling, and event-level timing measures. We also compare labels across rollout policies to quantify policy-conditioned variation and use a limited braking diagnostic to examine the boundary between offline monitoring and online intervention.
\end{enumerate}

The study concerns monitoring and evaluation rather than control design. The monitor estimates whether the current rollout context is associated with a short-horizon adverse outcome; selecting a safe response remains a separate problem addressed by planners, safety filters, policy-switching methods, and runtime-assurance systems~\cite{shalev2017formal,DBLP:journals/tits/HoelWL23,DBLP:conf/itsc/KouYPSLL25}.

The remainder of the paper is organized as follows. Section~\ref{sec:related_work} reviews surrogate safety measures, accident and VRU risk prediction, failure monitoring, and online safety methods. Section~\ref{sec:method} presents the monitoring formulation, rollout policies, labels, feature groups, and evaluation protocol. Section~\ref{sec:results} reports the prediction, alert-budget, uncertainty, and policy-conditioning results. Section~\ref{sec:discussion} interprets the findings and their limitations, and Section~\ref{sec:conclusion} concludes the paper.

\section{Related Work}
\label{sec:related_work}

This section reviews four areas relevant to policy-conditioned short-horizon failure monitoring: surrogate safety measures, accident and VRU prediction, learned failure monitoring, and online safety methods.

\subsection{Surrogate Safety and Criticality Measures}
\label{subsec:related_surrogate_safety}

Surrogate safety measures and criticality metrics are widely used to characterize driving risk. Reviews of automated-driving criticality measures cover time-to-collision (TTC), post-encroachment time (PET), time headway, deceleration-based indicators, and related proximity and conflict measures~\cite{westhofen2023criticality,wang2021review}. These quantities remain valuable because they are interpretable, computationally efficient, and applicable across diverse traffic settings. Formal approaches such as Responsibility-Sensitive Safety (RSS) provide a related line of work by defining interpretable safety constraints for autonomous vehicles~\cite{shalev2017formal}.

In this study, distance and TTC are treated as substantive baselines rather than simple heuristic references. In addition to fixed rules, we evaluate a learned Distance/TTC monitor that maps the same surrogate quantities to short-horizon rollout outcomes. This comparison tests whether broader current context provides predictive information beyond calibrated proximity and TTC signals.

\subsection{Accident Anticipation and VRU Prediction}
\label{subsec:related_accident_vru}

Accident anticipation has been studied extensively in intelligent transportation and computer vision. Prior methods predict future crashes from dashcam video using recurrent or attention-based models and accident-oriented benchmarks~\cite{chan2016anticipating,fang2019dada}. Related work forecasts time-to-collision from monocular video, demonstrating that collision proximity can be estimated from temporal visual observations~\cite{manglik2019forecasting}.

VRU-focused research addresses pedestrian and cyclist behavior, intention, and collision risk. Datasets such as JAAD and PIE support pedestrian attention, crossing-intention, and trajectory-prediction research from onboard video~\cite{DBLP:journals/corr/KotserubaRT16,DBLP:conf/iccv/RasouliKKT19}. Recent work continues to improve pedestrian-intention prediction in urban scenes~\cite{DBLP:journals/tits/AzarmiRW25}, while other studies estimate VRU collision risk from communication and interaction data~\cite{DBLP:journals/sensors/RibeiroNS23}.

The prediction target in this paper is different. Rather than estimating pedestrian intention or detecting an externally annotated accident, we monitor whether the ego policy produces a short-horizon crash or failure outcome during a scenario rollout. The target is therefore conditioned on both the traffic scenario and the evaluated ego policy.

\subsection{Failure Prediction and Task-Relevant Monitoring}
\label{subsec:related_failure_monitors}

Learned failure prediction has also been applied directly to autonomous systems. Kuhn et al. proposed introspective failure prediction for autonomous driving using vehicle-state and camera information from disengagement data~\cite{DBLP:journals/tits/KuhnHPS22}. Farid et al. studied task-relevant failure detection for trajectory predictors by evaluating how prediction errors affect downstream planning cost~\cite{DBLP:conf/corl/FaridVIL022}. Planning-aware and task-informed prediction methods similarly evaluate prediction quality through its effect on downstream driving decisions rather than only through task-agnostic displacement metrics~\cite{DBLP:conf/ivs/IvanovicP22,DBLP:conf/iros/HuangRJMLW22}.

These studies establish failure monitoring and task-relevant evaluation as important research directions. The present work focuses on a different system level: it generates crash and failure labels directly from closed-loop ego-policy rollouts, compares those labels across policies, and evaluates whether current context predicts them beyond learned Distance/TTC features. The monitored object is therefore the behavior of the driving policy in the scenario, rather than a perception, forecasting, or planning component in isolation.

\subsection{Safe Reinforcement Learning and Runtime Assurance}
\label{subsec:related_safe_rl}

Online safety methods address how an autonomous-driving system should act under uncertainty or elevated risk. Ensemble Quantile Networks estimate aleatoric and epistemic uncertainty for reinforcement-learning-based driving and use these estimates to improve behavior under occlusion and distribution shift~\cite{DBLP:journals/tits/HoelWL23}. Uncertainty-aware model-based reinforcement learning incorporates uncertainty into learned dynamics and decision-making~\cite{DBLP:journals/corr/abs-2106-12194}. Safe-RL methods with epistemic uncertainty adapt safety constraints and may include deployment-time intervention mechanisms~\cite{DBLP:journals/tits/ZhangLLLL24}. Related work in MetaDrive studies conservative policy switching under uncertain traffic conditions~\cite{li2022metadrive,DBLP:conf/itsc/KouYPSLL25}.

These approaches address online action selection, policy adaptation, or fallback control. The present study instead evaluates an offline monitoring question: whether short-horizon outcomes of an ego-policy rollout can be identified from the current context. The monitor estimates risk but does not select a corrective action.

Overall, the closest distinction is between the object being monitored and the purpose of the prediction. Prior accident and VRU methods primarily predict external events or road-user behavior, while component-monitoring work evaluates failures of perception, prediction, or planning modules. This paper monitors the outcome of the ego policy itself and examines how the resulting labels vary across policies. Unlike safe-RL and runtime-assurance methods, the analysis evaluates monitoring rather than online intervention.

\section{Method and Experimental Protocol}
\label{sec:method}

Figure~\ref{fig:pipeline_policy_conditioned_monitoring} summarizes the analysis pipeline. This section defines the policy-conditioned monitoring formulation, rollout setting, outcome labels, feature groups, and monitor models.

\subsection{Policy-Conditioned Short-Horizon Monitoring}
\label{subsec:policy_conditioned_monitoring}

Let $\mathcal{S}$ denote a set of driving scenarios, and let $\pi$ denote a driving policy evaluated in scenario $s \in \mathcal{S}$. A rollout of policy $\pi$ in scenario $s$ produces a trajectory
\begin{equation}
    \tau^{\pi}_{s} =
    \{(x^{\pi}_{s,t}, a^{\pi}_{s,t}, z^{\pi}_{s,t})\}_{t=1}^{T_s},
\end{equation}
where $x^{\pi}_{s,t}$ contains current-step monitor features, $a^{\pi}_{s,t}$ is the executed action, and $z^{\pi}_{s,t}$ contains simulator variables used for labeling and evaluation.

For a monitoring horizon $H$, the policy-conditioned outcome label is
\begin{equation}
    y^{\pi}_{s,t,H} = g(\tau^{\pi}_{s}, t, H),
\end{equation}
where $g(\cdot)$ maps a segment of the rollout to a binary label. We use $H=30$ decision steps. With the approximately $0.1$-s control interval used in the experiments, this corresponds to a monitoring horizon of approximately $3.0$ s. The implemented window is current-inclusive: after sorting each rollout by step, the label at $t$ is computed from rows $t,\ldots,t+H$.

Because the label is generated from the trajectory induced by policy $\pi$, the same scenario may receive different labels under different policies. Given the current-step features, the monitor produces a score
\begin{equation}
    \hat{p}^{\pi}_{s,t} = f_{\theta}(x^{\pi}_{s,t}),
\end{equation}
representing the estimated likelihood of the target outcome within the monitoring window. The scores are used for ranking, thresholded evaluation, and event-level analysis.

\begin{table*}[t!]
\centering
\caption{Short-horizon outcome labels used in the analysis.}
\label{tab:target_labels}
\begin{tabular}{lll}
\toprule
\textbf{Paper label} & \textbf{Role} & \textbf{Definition} \\
\midrule
Future failure-30 &
Primary &
Crash or out-of-road in $t,\ldots,t+30$ \\
Future crash-30 &
Primary &
Crash in $t,\ldots,t+30$ \\
Composite VRU-risk-30 &
Secondary &
Near-VRU, low-TTC, crash, or out-of-road in $t,\ldots,t+30$ \\
\bottomrule
\end{tabular}
\end{table*}

\subsection{ScenarioNet VRU Rollouts and Policies}
\label{subsec:rollouts_policies}

The experiments use ScenarioNet-formatted VRU interaction scenarios executed in MetaDrive~\cite{li2022metadrive,li2023scenarionet}. Of the 500 selected scenarios, 491 are derived from the Waymo Open Motion Dataset and 9 from nuScenes mini. The experimental unit is one policy rollout in one scenario. Each rollout produces step-level logs containing ego state, route progress, nearby-object information, approximate relative-speed and TTC quantities, and simulator outcome indicators.

The learned policies use the ScenarioEnv continuous action interface, with steering and longitudinal-control actions bounded to $[-1,1]^2$. Their base input is a 161-dimensional ScenarioEnv vector observation. The tracking controller is not learned; it follows the logged self-driving-car reference trajectory using the current ego pose and speed, pure-pursuit steering, and PID speed control.

The rollout set contains the tracking controller, a standard behavior-cloning policy (\textsc{BC-Default}), a reference-conditioned behavior-cloning policy (\textsc{BC-Ref}), and two reinforcement-learning policies (\textsc{SAC-250k} and \textsc{CrossQ-250k}). \textsc{BC-Default} is a multilayer perceptron trained to imitate tracking-controller actions from the base ScenarioEnv observation. \textsc{BC-Ref} uses the same behavior-cloning architecture but augments the observation with reference information describing lookahead geometry, distance and heading errors, target speed, speed error, curvature, and route progress.

\textsc{BC-Ref} is the primary learned policy used for monitor training and evaluation because its rollout performance is close to that of the tracking controller. \textsc{BC-Default}, \textsc{SAC-250k}, and \textsc{CrossQ-250k} are used for cross-policy label comparisons. The reinforcement-learning policies were trained for 250k steps in procedural MetaDrive rather than in the ScenarioNet setting. Episode-level policy performance is reported in Section~\ref{subsec:rollout_policy_characterization}.

\subsection{Outcome Labels}
\label{subsec:outcome_labels}

Outcome labels are generated from the per-step rollout logs using the current-inclusive window defined in Section~\ref{subsec:policy_conditioned_monitoring}. Thus, a 30-step label at timestep $t$ is computed over rows $t,\ldots,t+30$ after sorting each rollout by step.

The two primary targets are Future failure-30 and Future crash-30. Future failure-30 is positive if a crash or out-of-road event occurs within the monitoring window. Future crash-30 is positive if a crash occurs within the same window. The crash indicator is the generic MetaDrive/ScenarioEnv crash flag and aggregates collisions with vehicles, objects, buildings, sidewalks, and humans. The out-of-road indicator is the ScenarioEnv flag triggered under the configured relaxed criterion when lateral deviation from the reference route exceeds its threshold. Table~\ref{tab:target_labels} summarizes the three outcome labels and their roles in the analysis.

Composite VRU-risk-30 is a secondary label that is positive if at least one of four conditions occurs within the window: nearest-VRU distance of at most $5$ m, approximate TTC to the nearest VRU of at most $1.5$ s, crash, or out-of-road. VRUs are active objects classified as pedestrians or cyclists. Missing distance or TTC values do not activate the corresponding conditions. Because this label includes distance- and TTC-derived outcomes that overlap with some current-step monitor inputs, the main analysis centers on the failure and crash labels.

\subsection{Feature Groups and Monitors}
\label{subsec:feature_groups_monitors}

All monitor inputs are current-step quantities available at time $t$. Future variables, outcome labels, scenario and policy identifiers, rewards, and termination indicators are excluded. We evaluate four feature groups:

\begin{itemize}
    \item \textbf{Distance/TTC monitor}: nearest-VRU distance and approximate TTC. This is the main learned surrogate baseline.
    
    \item \textbf{Surrogate-kinematics monitor}: nearest-VRU distance, approximate TTC, approximate relative speed, and ego speed.
    
    \item \textbf{Context-only monitor}: route completion, ego heading, number of active objects, nearest-object distance, and nearest-vehicle distance. Explicit pedestrian, cyclist, and VRU distances, approximate TTC, and approximate relative speed are excluded.
    
    \item \textbf{Full-context monitor}: ego speed, route completion, nearest-object and nearest-vehicle distances, pedestrian, cyclist, and VRU distances, approximate relative speed, and approximate TTC.
\end{itemize}

The context-only monitor tests whether broader scene and ego-state information remains predictive after explicit VRU distance and TTC quantities are removed. Route completion is a current-step progress variable and may encode the phase of the scenario.

For every target and feature group, we train a gradient-boosted decision-tree classifier. The same model family is used throughout so that differences can be attributed to the input features rather than to the learning algorithm.

We also evaluate fixed distance/TTC rules as interpretable references. The learned Distance/TTC monitor is the principal surrogate baseline because it calibrates the same proximity and TTC quantities directly to the outcome labels.

\subsection{Train/Validation/Test Protocol}
\label{subsec:train_val_test_protocol}

All supervised monitor experiments use a fixed scenario-level train/validation/test split with an approximately 70/15/15 allocation. The final \textsc{BC-Ref} dataset contains 327 training scenarios, 90 validation scenarios, and 83 test scenarios, corresponding to 41,336, 12,856, and 10,273 labeled decision steps, respectively. Each scenario appears in only one subset, so temporally adjacent steps from the same rollout cannot cross partition boundaries.

The timestep-level positive rates for Future failure-30 are 11.63\%, 11.40\%, and 7.76\% in the training, validation, and test subsets. The corresponding rates for Future crash-30 are 11.50\%, 11.22\%, and 7.73\%, while Composite VRU-risk-30 has rates of 28.94\%, 29.92\%, and 28.46\%. Because the primary outcomes are imbalanced, the evaluation emphasizes AUPRC, recall under constrained alert rates, and scenario-level uncertainty estimates rather than accuracy.

For each target and feature group, the monitor is fitted on the training subset. The validation subset is used to select the default threshold by F1 score and to select thresholds that approximate alert budgets of 0.05, 0.10, 0.20, 0.25, and 0.50. All final metrics are computed on the held-out test subset without further threshold adjustment.

Uncertainty is estimated by bootstrap resampling test-set scenarios. Resampling is performed over scenario identifiers rather than individual decision steps to preserve within-scenario temporal dependence. Metrics requiring both classes, including AUROC, are omitted from bootstrap samples containing only one class.

\begin{figure}[t]
    \centering
    \includegraphics[width=\columnwidth]{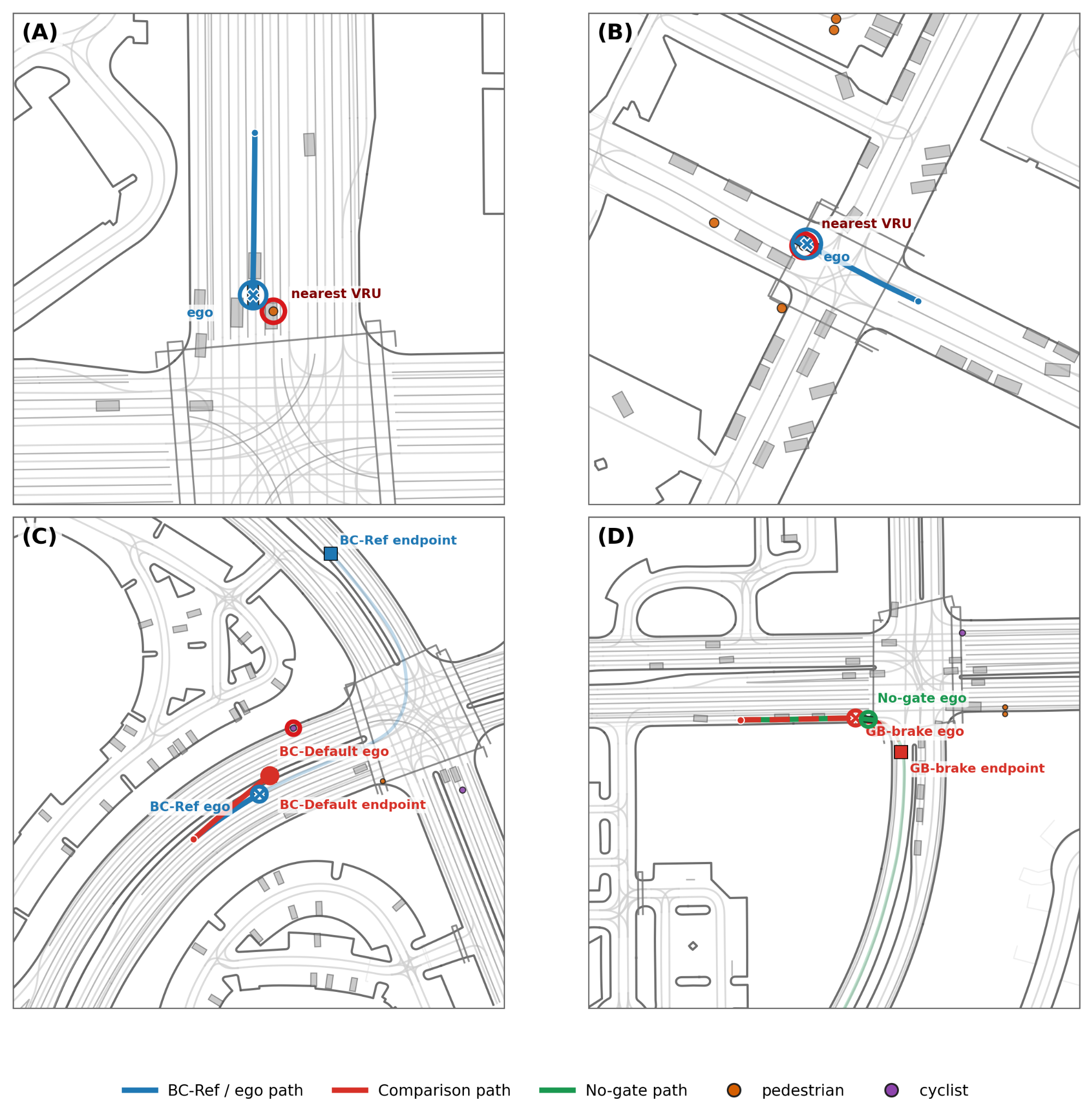}
    \caption{Qualitative examples from the evaluated ScenarioNet/MetaDrive rollouts. (A) A representative vulnerable-road-user interaction showing the map geometry, ego trajectory, surrounding traffic, and the nearest VRU at the selected frame. (B) A close-interaction case in which the ego vehicle is near a VRU in an intersection geometry. (C) A same-scenario cross-policy comparison in which \textsc{BC-Ref} and \textsc{BC-Default} produce different trajectories and endpoints, illustrating policy-conditioned rollout behavior. (D) A braking-diagnostic example in which the no-gate rollout continues while the naive gradient-boosting braking rollout stalls, illustrating that offline monitor alerts do not by themselves define an effective control response. The panels are generated from stored ScenarioNet scenarios and existing rollout logs and are provided as qualitative illustrations rather than as additional quantitative evidence.}
    \label{fig:qualitative_rollout_cases}
\end{figure}

\subsection{Offline Evaluation Metrics}
\label{subsec:evaluation_metrics}

Ranking performance is evaluated using area under the precision--recall curve (AUPRC) and area under the receiver operating characteristic curve (AUROC). At a selected threshold $\tau$, we report precision, recall, F1 score, Brier score, and alert rate,
\begin{equation}
    r_{\mathrm{alert}}(\tau) =
    \frac{1}{N}\sum_{s,t}
    \mathbb{I}\left[\hat{p}^{\pi}_{s,t} \geq \tau\right],
\end{equation}
where $N$ is the number of evaluated decision steps. Learned-monitor thresholds are selected on the validation subset according to the protocol in Section~\ref{subsec:train_val_test_protocol}. Fixed distance/TTC rules use their predefined thresholds.

We also compute event-window metrics on the test subset. For a given target, an event window is a contiguous sequence of positive labeled steps within a scenario. Its onset and end are the first and last positive steps in that sequence. An event is detected when at least one alert occurs no later than the end of its window, and event recall is the fraction of event windows detected.

For each detected event window, lead time is
\begin{equation}
    \ell_e =
    t^{\mathrm{onset}}_e - t^{\mathrm{alert}}_e,
\end{equation}
where $t^{\mathrm{onset}}_e$ is the event onset and $t^{\mathrm{alert}}_e$ is the earliest alert eligible for that window. Positive values indicate an alert before the window begins, zero indicates an alert at onset, and negative values indicate an alert after onset but before the window ends.

Distinct contiguous positive windows within the same scenario are counted as separate events. Alerts are not consumed after a detection; consequently, one early alert may be eligible for more than one later event window. Event-window recall is therefore interpreted together with timestep-level precision, recall, F1 score, and alert rate.

\begin{table}[t!]
\centering
\caption{Episode-level performance of the rollout policies.}
\label{tab:policy_performance}
\resizebox{\columnwidth}{!}{
\begin{tabular}{lccccc}
\toprule
\textbf{Policy} & \textbf{Episodes} & \textbf{Arrival} & \textbf{Out-of-road} & \textbf{Crash} & \textbf{Route comp.} \\
\midrule
Tracking controller & 500 & 0.866 & 0.034 & 0.030 & 0.679 \\
\textsc{BC-Ref} & 500 & 0.866 & 0.030 & 0.026 & 0.687 \\
\textsc{BC-Default} & 200 & 0.650 & 0.295 & 0.100 & 0.652 \\
\textsc{SAC-250k} & 200 & 0.195 & 0.510 & 0.090 & 0.127 \\
\textsc{CrossQ-250k} & 200 & 0.180 & 0.295 & 0.090 & 0.171 \\
\bottomrule
\end{tabular}
}
\end{table}

\begin{figure*}[t!]
    \centering
    \subfloat[AUPRC by target and monitor.]{
        \includegraphics[width=0.48\textwidth]{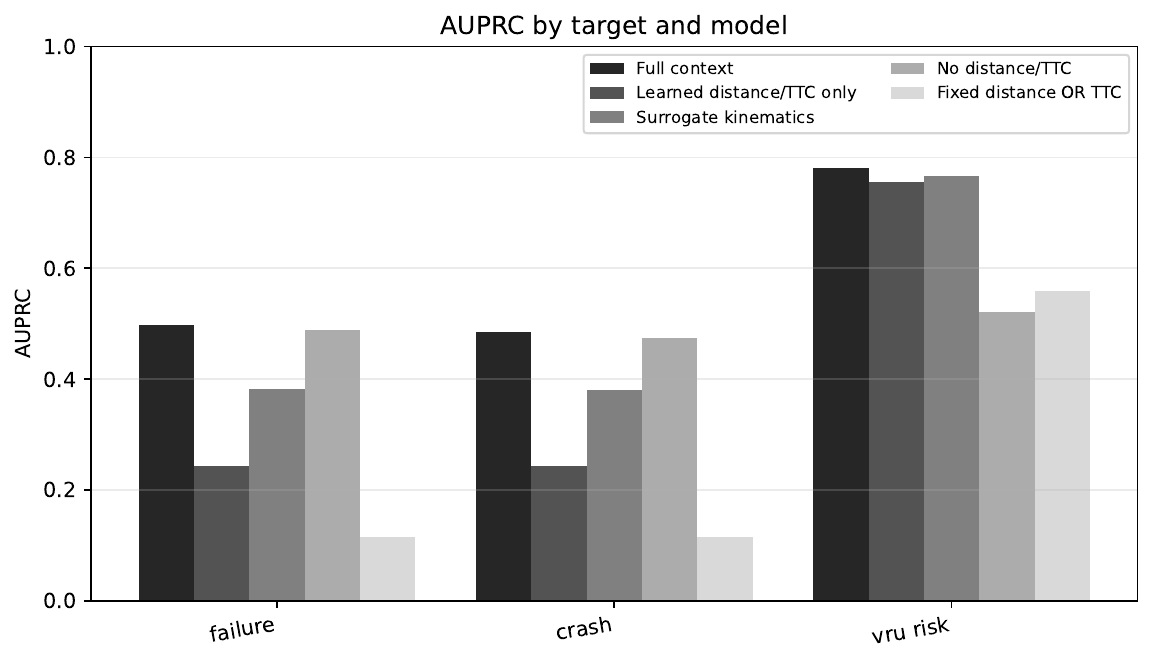}
        \label{fig:main_auprc}
    }
    \hfill
    \subfloat[AUROC by target and monitor.]{
        \includegraphics[width=0.48\textwidth]{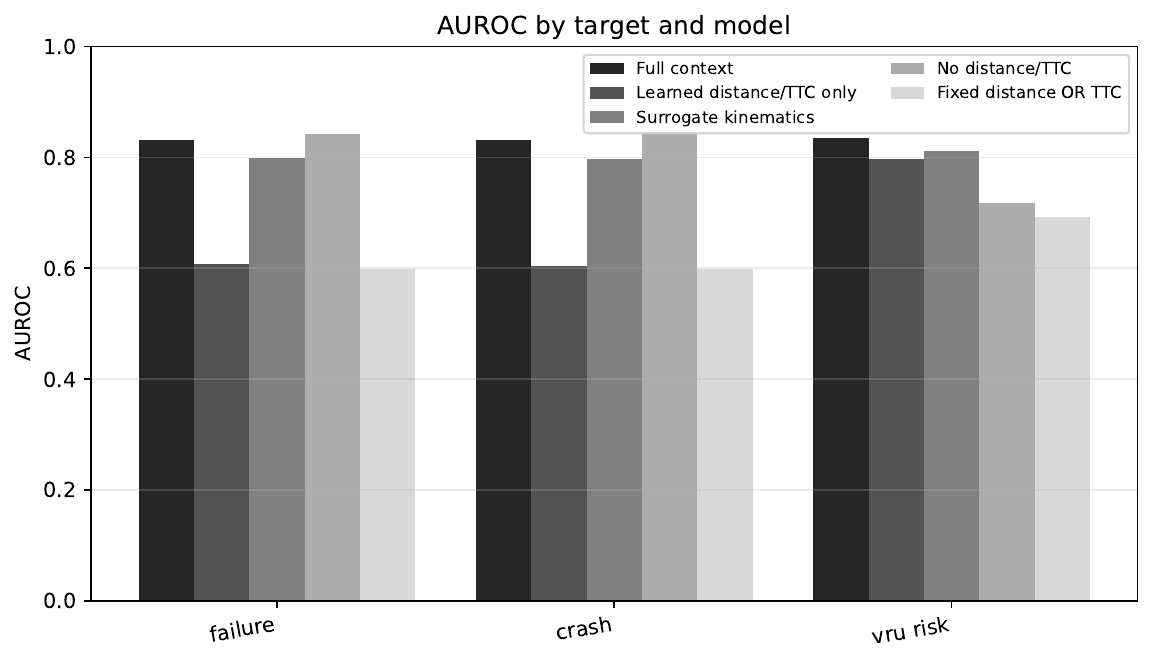}
        \label{fig:main_auroc}
    }
    \caption{Ranking performance on the primary outcome labels and the secondary composite VRU-risk label. The full-context monitor provides the largest gains over the learned Distance/TTC monitor on the failure and crash targets.}
    \label{fig:main_ranking_metrics}
\end{figure*}

\subsection{Policy-Conditioning Analysis}
\label{subsec:policy_conditioning_method}

Policy conditioning is evaluated by comparing outcome labels across policies on their shared scenario identifiers. For policy $\pi$ and scenario $s$, the scenario-level binary label is
\begin{equation}
    Y^{\pi}_{s} =
    \mathbb{I}\left[\max_t y^{\pi}_{s,t,H}=1\right],
\end{equation}
so a scenario is positive when at least one of its decision steps has a positive short-horizon label.

We also compute the scenario-level positive-label fraction,
\begin{equation}
    R^{\pi}_{s} =
    \frac{1}{T_s}\sum_{t=1}^{T_s}y^{\pi}_{s,t,H},
\end{equation}
which measures the proportion of decision steps labeled positive in that policy rollout.

For each policy pair, the analysis is restricted to shared scenarios. We report the scenario-level label-change rate, Jaccard similarity between positive scenario sets, Pearson and Spearman correlations of positive-label fractions, and counts of scenarios that are positive under both policies, negative under both policies, or positive under only one policy.

\subsection{Online Braking Diagnostic}
\label{subsec:online_braking_diagnostic_method}

The online braking diagnostic applies a fixed braking response whenever the selected offline monitor exceeds its threshold. The diagnostic uses the same monitor scores and validation-selected operating points as the offline evaluation. It is included to measure the task-level effect of directly mapping an alert to a generic braking action; no fallback planner or additional intervention policy is optimized.

\section{Results}
\label{sec:results}

\begin{table*}[t!]
\centering
\caption{Prediction performance for the two primary outcome labels and the secondary composite VRU-risk label. Distance/TTC is the main learned surrogate baseline.}
\label{tab:main_prediction_metrics}
\resizebox{\textwidth}{!}{
\begin{tabular}{llccccccccc}
\toprule
\textbf{Target} & \textbf{Monitor} & \textbf{AUPRC} & \textbf{AUROC} & \textbf{F1} & \textbf{Brier} & \textbf{Precision} & \textbf{Recall} & \textbf{Alert rate} & \textbf{Event recall} & \textbf{Mean lead} \\
\midrule
Future failure-30 & Full context & 0.498 & 0.831 & 0.487 & 0.055 & 0.433 & 0.556 & 0.100 & 0.929 & 11.308 \\
Future failure-30 & Distance/TTC & 0.244 & 0.608 & 0.206 & 0.070 & 0.139 & 0.400 & 0.224 & 0.929 & 19.077 \\
Future failure-30 & Surrogate kinematics & 0.383 & 0.800 & 0.376 & 0.061 & 0.277 & 0.586 & 0.164 & 0.929 & 21.000 \\
Future failure-30 & Context only & 0.489 & 0.841 & 0.418 & 0.055 & 0.324 & 0.588 & 0.141 & 0.929 & 9.154 \\
\midrule
Future crash-30 & Full context & 0.485 & 0.832 & 0.507 & 0.055 & 0.496 & 0.519 & 0.081 & 1.000 & 6.692 \\
Future crash-30 & Distance/TTC & 0.244 & 0.605 & 0.204 & 0.069 & 0.136 & 0.404 & 0.230 & 1.000 & 18.538 \\
Future crash-30 & Surrogate kinematics & 0.380 & 0.797 & 0.393 & 0.061 & 0.306 & 0.549 & 0.139 & 1.000 & 17.615 \\
Future crash-30 & Context only & 0.474 & 0.846 & 0.423 & 0.055 & 0.352 & 0.531 & 0.117 & 1.000 & 7.154 \\
\midrule
Composite VRU-risk-30 & Full context & 0.782 & 0.835 & 0.692 & 0.120 & 0.736 & 0.653 & 0.252 & 0.967 & 16.845 \\
Composite VRU-risk-30 & Distance/TTC & 0.755 & 0.797 & 0.667 & 0.127 & 0.707 & 0.631 & 0.254 & 0.983 & 24.542 \\
\bottomrule
\end{tabular}
}
\end{table*}

This section reports rollout-policy performance, monitor prediction results, feature ablations, matched alert-budget evaluation, bootstrap uncertainty, cross-policy label variation, and the online braking diagnostic.

\subsection{Rollout Policy Characterization}
\label{subsec:rollout_policy_characterization}

Table~\ref{tab:policy_performance} summarizes the episode-level performance of the evaluated policies. \textsc{BC-Ref} is the primary learned policy used for monitor training and evaluation because its arrival, crash, and out-of-road rates are close to those of the tracking controller on the 500-scenario subset. \textsc{BC-Default}, \textsc{SAC-250k}, and \textsc{CrossQ-250k} produce weaker rollouts in this setting and are used primarily for the cross-policy analysis.

Figure~\ref{fig:qualitative_rollout_cases} provides qualitative examples of the evaluated ScenarioNet/MetaDrive rollouts, including a representative VRU interaction, a close-interaction case, a same-scenario cross-policy comparison, and a braking-diagnostic example.

\subsection{Failure and Crash Prediction}
\label{subsec:failure_crash_prediction_results}

Figure~\ref{fig:main_ranking_metrics} shows ranking performance, while Table~\ref{tab:main_prediction_metrics} reports thresholded and event-level metrics. The step-level positive rates are 0.110 for Future failure-30, 0.108 for Future crash-30, and 0.291 for Composite VRU-risk-30.

For Future failure-30, the full-context monitor increases AUPRC from 0.244 to 0.498 relative to the learned Distance/TTC monitor, while F1 increases from 0.206 to 0.487. For Future crash-30, AUPRC increases from 0.244 to 0.485 and F1 from 0.204 to 0.507. AUROC, precision, recall, and Brier score follow the same overall pattern.

The improvement is concentrated on the two outcome labels. On Composite VRU-risk-30, the full-context and Distance/TTC monitors are closer, with AUPRC values of 0.782 and 0.755, respectively. Event recall is high and nearly identical across monitors for the primary targets, so the main separation is in ranking and row-level thresholded performance.

\subsection{Feature Ablations}
\label{subsec:feature_ablation_results}

Table~\ref{tab:full_context_deltas} summarizes the difference between the full-context and learned Distance/TTC monitors. The AUPRC gains are 0.255 for Future failure-30 and 0.241 for Future crash-30, compared with 0.027 for Composite VRU-risk-30.

The context-only monitor, which excludes explicit VRU, pedestrian, and cyclist distances together with approximate TTC and relative speed, remains close to the full-context monitor. Its AUPRC is 0.489 for Future failure-30 and 0.474 for Future crash-30, compared with 0.498 and 0.485 for the full-context monitor. Thus, much of the predictive signal remains available in ego-state, route-progress, and broader scene-context variables even when explicit VRU distance and TTC features are removed.

\begin{table*}[t]
\centering
\caption{Full-context deltas relative to the learned Distance/TTC monitor. Positive values favor the full-context monitor, except for Brier score, where lower values are better.}
\label{tab:full_context_deltas}
\resizebox{\textwidth}{!}{
\begin{tabular}{lcccccccc}
\toprule
\textbf{Target} & \textbf{$\Delta$AUPRC} & \textbf{$\Delta$AUROC} & \textbf{$\Delta$F1} & \textbf{$\Delta$Brier} & \textbf{$\Delta$Precision} & \textbf{$\Delta$Recall} & \textbf{$\Delta$Event recall} & \textbf{$\Delta$Mean lead} \\
\midrule
Future failure-30 & 0.255 & 0.223 & 0.280 & -0.015 & 0.294 & 0.156 & 0.000 & -4.615 \\
Future crash-30 & 0.241 & 0.227 & 0.304 & -0.015 & 0.360 & 0.115 & 0.000 & -4.769 \\
Composite VRU-risk-30 & 0.027 & 0.037 & 0.025 & -0.007 & 0.029 & 0.022 & -0.017 & -12.149 \\
\bottomrule
\end{tabular}
}
\end{table*}

\subsection{Matched Alert-Budget Evaluation}
\label{subsec:matched_budget_results}

\begin{figure*}[t]
    \centering
    \subfloat[Future failure-30 recall.]{
        \includegraphics[width=0.48\textwidth]{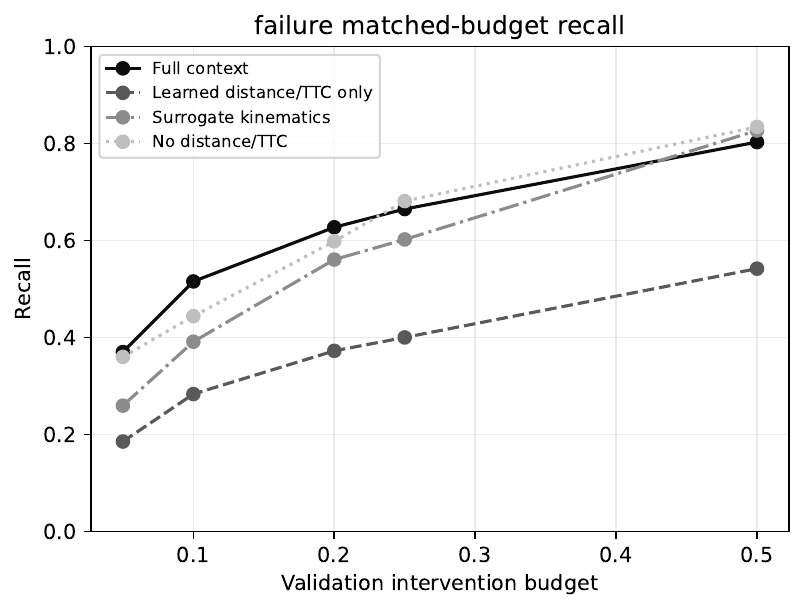}
        \label{fig:failure_budget_recall}
    }
    \hfill
    \subfloat[Future failure-30 F1.]{
        \includegraphics[width=0.48\textwidth]{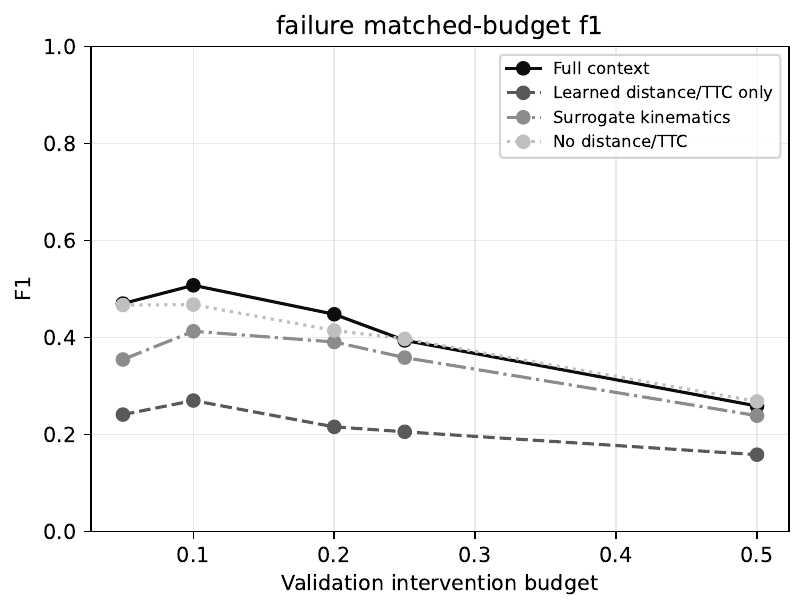}
        \label{fig:failure_budget_f1}
    }

    \vspace{0.5em}

    \subfloat[Future crash-30 recall.]{
        \includegraphics[width=0.48\textwidth]{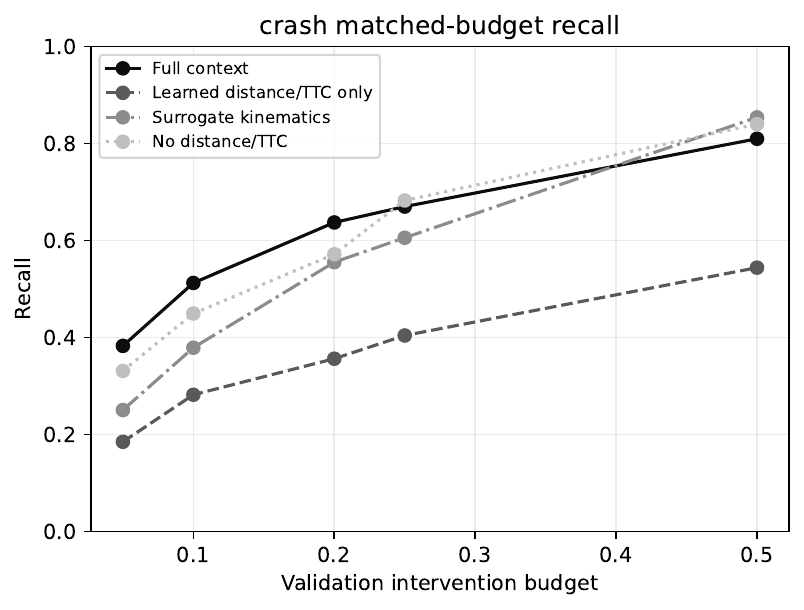}
        \label{fig:crash_budget_recall}
    }
    \hfill
    \subfloat[Future crash-30 F1.]{
        \includegraphics[width=0.48\textwidth]{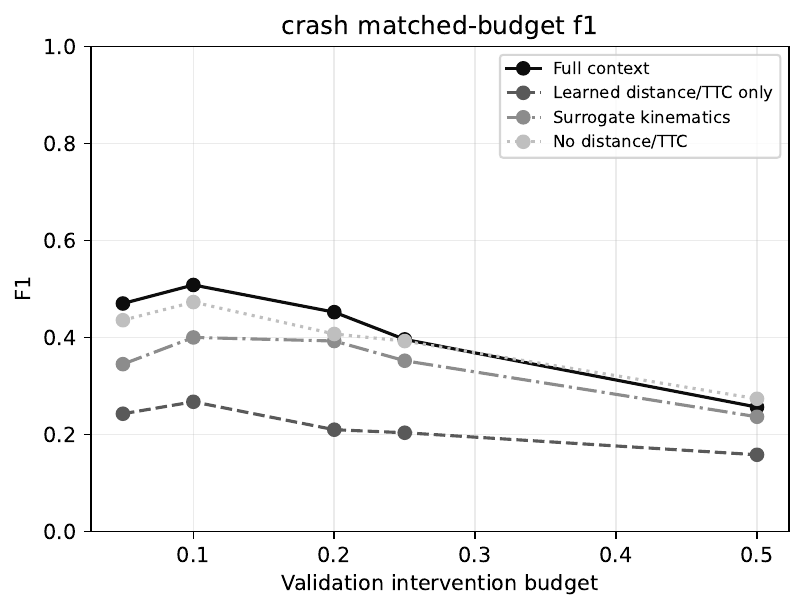}
        \label{fig:crash_budget_f1}
    }
    \caption{Recall and F1 under validation-selected alert budgets for the primary outcome labels. Thresholds selected on validation are applied unchanged to the test split, so realized test alert rates may differ from the nominal budgets.}
    \label{fig:matched_budget_evaluation}
\end{figure*}

Figure~\ref{fig:matched_budget_evaluation} shows recall and F1 across alert budgets, and Table~\ref{tab:matched_budget_compact} reports the 20\% and 25\% operating points. At the 20\% target budget, the full-context monitor reaches recall of 0.627 for Future failure-30 and 0.637 for Future crash-30, compared with 0.373 and 0.356 for Distance/TTC. F1 increases from 0.216 to 0.448 for failure and from 0.210 to 0.452 for crash.

The same pattern holds at the 25\% target budget. The realized alert rates on the test split are lower than the nominal validation budgets for the full-context monitor, as shown in Table~\ref{tab:matched_budget_compact}.

\begin{table*}[t!]
\centering
\caption{Matched alert-budget results at target budgets of 0.20 and 0.25. Thresholds are selected on the validation split, and alert rates are measured on the held-out test split.}
\label{tab:matched_budget_compact}
\resizebox{\textwidth}{!}{
\begin{tabular}{llccccccc}
\toprule
\textbf{Target} & \textbf{Monitor} & \textbf{Target budget} & \textbf{Precision} & \textbf{Recall} & \textbf{F1} & \textbf{Test alert rate} & \textbf{Event recall} & \textbf{Mean lead} \\
\midrule
Future failure-30 & Distance/TTC & 0.20 & 0.152 & 0.373 & 0.216 & 0.190 & 0.929 & 17.615 \\
Future failure-30 & Full context & 0.20 & 0.348 & 0.627 & 0.448 & 0.140 & 0.929 & 13.000 \\
Future failure-30 & Distance/TTC & 0.25 & 0.138 & 0.400 & 0.206 & 0.224 & 0.929 & 19.077 \\
Future failure-30 & Full context & 0.25 & 0.280 & 0.665 & 0.394 & 0.184 & 0.929 & 13.769 \\
\midrule
Future crash-30 & Distance/TTC & 0.20 & 0.149 & 0.356 & 0.210 & 0.185 & 1.000 & 17.846 \\
Future crash-30 & Full context & 0.20 & 0.351 & 0.637 & 0.452 & 0.140 & 1.000 & 13.077 \\
Future crash-30 & Distance/TTC & 0.25 & 0.136 & 0.404 & 0.204 & 0.229 & 1.000 & 18.538 \\
Future crash-30 & Full context & 0.25 & 0.281 & 0.670 & 0.396 & 0.184 & 1.000 & 13.769 \\
\bottomrule
\end{tabular}
}
\end{table*}

\subsection{Bootstrap Uncertainty and Lead Time}
\label{subsec:bootstrap_lead_time_results}

Scenario-level bootstrap resampling yields the same directional ranking. For Future failure-30, the full-context AUPRC is 0.498 with a 95\% interval of $[0.191,\,0.712]$, compared with 0.244 $[0.084,\,0.444]$ for Distance/TTC. For Future crash-30, the corresponding values are 0.485 $[0.182,\,0.694]$ and 0.244 $[0.094,\,0.433]$. The intervals overlap, reflecting the uncertainty associated with the sparse primary outcomes.

Lead time favors the surrogate-based monitors. The mean lead time for Future failure-30 is 11.308 steps for the full-context monitor and 19.077 steps for Distance/TTC; for Future crash-30, the corresponding values are 6.692 and 18.538 steps. The full-context monitor therefore improves discrimination and thresholded detection, whereas Distance/TTC tends to produce earlier alerts.

\subsection{Policy-Conditioned Risk Profiles}
\label{subsec:policy_conditioning_results}

\begin{figure}[b]
    \centering
    \includegraphics[width=\columnwidth]{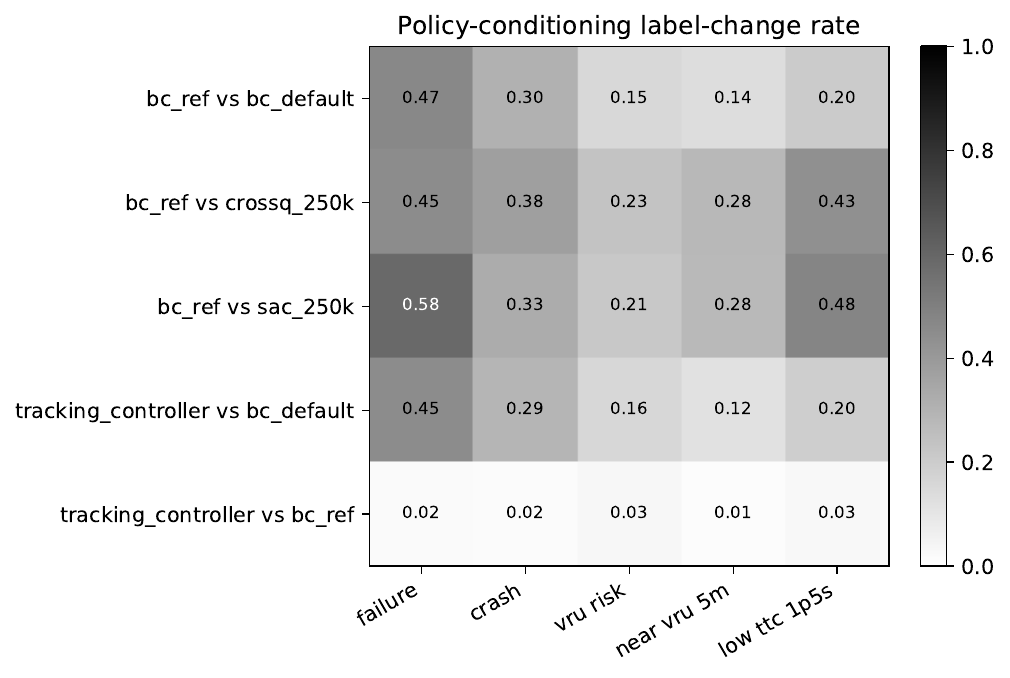}
    \caption{Scenario-level label-change rates across policy pairs. The largest differences occur between \textsc{BC-Ref} and \textsc{BC-Default}, while the tracking controller and \textsc{BC-Ref} produce similar labels.}
    \label{fig:policy_conditioning_label_change}
\end{figure}

Figure~\ref{fig:policy_conditioning_label_change} and Table~\ref{tab:policy_conditioning} summarize the cross-policy analysis. Between \textsc{BC-Ref} and \textsc{BC-Default}, the scenario-level label changes in 46.5\% of shared scenarios for Future failure-30 and 30.5\% for Future crash-30. The corresponding Spearman correlations of scenario-level positive-label fractions are 0.199 and 0.379.

The tracking-controller/\textsc{BC-Ref} comparison is substantially more stable. Label-change rates are 2.0\% for Future failure-30 and 1.8\% for Future crash-30, with Spearman correlations of 0.940 and 0.951. The cross-policy differences therefore increase when rollout behavior differs and remain small when the policies produce similar trajectories.

\subsection{Online Braking Diagnostic}
\label{subsec:online_braking_results}

The no-gate rollout achieves an arrival rate of 0.860 and mean route completion of 0.753. Applying the best-F1 braking gate reduces these values to 0.350 and 0.625, respectively, with greater degradation at higher-recall thresholds. Directly converting monitor alerts into a generic braking response therefore reduces task performance in this diagnostic.

\section{Discussion}
\label{sec:discussion}

The results show that short-horizon failure and crash outcomes in the evaluated VRU scenarios are more predictable from broader current context than from learned Distance/TTC features alone. They also show that the resulting labels depend on the policy generating the rollout. Together, these findings support policy-conditioned monitoring as a diagnostic component of scenario-based evaluation, while revealing tradeoffs in alert timing and clear limits on its use for online intervention.

\subsection{Context Beyond Distance and TTC}
\label{subsec:discussion_context}

The principal empirical finding is that the full-context monitor improves discrimination and matched-budget detection of 30-step failure and crash outcomes relative to the learned Distance/TTC monitor. Because the latter calibrates proximity and TTC directly to the same outcome labels, the difference cannot be attributed solely to comparing a learned model with fixed heuristic thresholds. In the evaluated scenarios, instantaneous VRU proximity and TTC explain only part of the short-horizon failure signal.

The feature ablations clarify where the remaining information arises. The context-only monitor, which excludes explicit VRU, pedestrian, and cyclist distances, as well as approximate TTC and relative speed, performs similarly to the full-context monitor on the primary outcomes. Broader current-state variables (including ego state, route progress, and surrounding-scene information) therefore carry substantial predictive information. The study does not establish that combining every available feature is uniquely beneficial; rather, it shows that failure and crash outcomes are not reducible to Distance/TTC features alone.

Distance and TTC nevertheless remain useful signals. They often produce earlier alerts, whereas the full-context monitor provides better discrimination, precision, F1 score, and matched-budget recall. The result is therefore an accuracy-earliness tradeoff rather than uniform superiority. An operational monitor would need to select its threshold based on the relative costs of false alarms, missed events, and delayed warnings.

The secondary composite VRU-risk label provides a complementary view of near-VRU, low-TTC, crash, and out-of-road conditions. Its smaller performance gap is consistent with the overlap between its distance/TTC-derived components and several monitor inputs. The primary interpretation, therefore, rests on the failure and crash labels, which are defined by simulator outcomes rather than by future surrogate safety conditions.

\begin{table*}[t!]
\centering
\caption{Policy-conditioned outcome-label analysis on shared scenarios.}
\label{tab:policy_conditioning}
\resizebox{\textwidth}{!}{
\begin{tabular}{llcccccc}
\toprule
\textbf{Target} & \textbf{Policy pair} & \textbf{Shared scen.} & \textbf{Pos. rate A} & \textbf{Pos. rate B} & \textbf{Label change} & \textbf{Jaccard} & \textbf{Spearman corr.} \\
\midrule
Future failure-30 & \textsc{BC-Ref} vs. \textsc{BC-Default} & 200 & 0.240 & 0.575 & 0.465 & 0.273 & 0.199 \\
Future crash-30 & \textsc{BC-Ref} vs. \textsc{BC-Default} & 200 & 0.240 & 0.405 & 0.305 & 0.358 & 0.379 \\
Future failure-30 & Tracking vs. \textsc{BC-Ref} & 500 & 0.190 & 0.198 & 0.020 & 0.902 & 0.940 \\
Future crash-30 & Tracking vs. \textsc{BC-Ref} & 500 & 0.188 & 0.194 & 0.018 & 0.910 & 0.951 \\
Future failure-30 & Tracking vs. \textsc{BC-Default} & 200 & 0.235 & 0.575 & 0.450 & 0.286 & 0.227 \\
Future crash-30 & Tracking vs. \textsc{BC-Default} & 200 & 0.235 & 0.405 & 0.290 & 0.376 & 0.409 \\
\bottomrule
\end{tabular}
}
\end{table*}

\subsection{Policy-Conditioned Scenario Evaluation}
\label{subsec:discussion_policy_conditioning}

The cross-policy analysis shows that the risk assigned to a scenario can change with the policy being evaluated. The clearest example is the comparison between \textsc{BC-Ref} and \textsc{BC-Default}, which produce substantially different scenario-level failure and crash labels on the same scenario set. A scenario label generated under one policy, therefore, cannot be assumed to characterize another policy that induces different behavior.

The similarity between the tracking controller and \textsc{BC-Ref} provides a complementary result. Because \textsc{BC-Ref} is trained to imitate reference-conditioned behavior, the two policies produce similar trajectories and risk profiles. Policy-conditioned labels thus remain stable when rollout behavior is similar and diverge when policies interact with the scenario differently.

This has a direct implication for scenario-based ITS evaluation. Scenario libraries are commonly summarized with fixed-difficulty or risk annotations, but these annotations can obscure policy-specific failure modes. Regenerating short-horizon outcome labels from each evaluated rollout allows a scenario to be characterized relative to the policy under test, rather than treated as intrinsically safe or unsafe.

\subsection{Scope and Limitations}
\label{subsec:discussion_limitations}

The analysis is limited to offline monitoring. The monitor estimates whether the current rollout context is associated with a short-horizon failure or crash, but it does not select a corrective action. The braking diagnostic illustrates this distinction: applying a generic braking response to monitor alerts reduces task performance. A deployable safety system would require a control-aware planner, safety filter, policy-switching mechanism, or runtime-assurance layer~\cite{shalev2017formal,DBLP:journals/tits/HoelWL23,DBLP:conf/itsc/KouYPSLL25}.


The failure and crash labels are sparse, and the scenario-level bootstrap intervals are not uniformly non-overlapping. The evidence supports a consistent empirical advantage for broader context on the evaluated split, but the magnitude of that advantage remains uncertain. Larger and more diverse scenario sets are needed to estimate performance more precisely.

Some design choices also limit interpretation. The 30-step labels use a current-inclusive window, and the context-only monitor retains route progress and other variables that may encode scenario phase. The analysis therefore establishes that information beyond explicit VRU distance and TTC is predictive, not that the monitor is independent of scenario structure. In addition, policy comparisons are restricted to shared scenarios, and the weaker reinforcement-learning policies are transfer diagnostics rather than competitive ScenarioNet policies. Consequently, the strongest policy-conditioning evidence comes from comparing the two behavior-cloning policies.

Finally, the baseline set is designed to isolate the offline monitoring question. It includes fixed and learned surrogate-safety baselines and context ablations, but does not reproduce online safe-RL, runtime assurance, or fallback control systems. Those approaches address action selection after risk has been detected, whereas the present study evaluates whether short-horizon policy outcomes can be identified from the current rollout context.

\section{Conclusion}
\label{sec:conclusion}

This paper examined policy-conditioned short-horizon failure monitoring for learned driving policies in ScenarioNet VRU interactions. The results show that broader current context improves the identification of 30-step failure and crash outcomes relative to a learned Distance/TTC monitor, indicating that these outcomes are not fully explained by instantaneous proximity and TTC alone.

The cross-policy analysis further shows that outcome labels depend on the policy generating the rollout. \textsc{BC-Ref} and \textsc{BC-Default} produce substantially different failure and crash labels on shared scenarios, whereas the tracking controller and \textsc{BC-Ref} remain similar. These findings support treating scenario risk as a property of the scenario--policy pair rather than assigning a single fixed risk label to the scenario.

The online braking diagnostic also establishes an important practical boundary: identifying states associated with short-horizon failure does not determine an effective control response. Directly mapping monitor alerts to braking reduces task performance, so online safety improvement requires a separate control-aware intervention mechanism.

Future work should first evaluate the monitoring framework on larger and more diverse scenario collections, including additional VRU-rich datasets, alternative monitoring horizons, and real-world driving logs. A second direction is cross-policy generalization, including stronger ScenarioNet policies and policies trained under different objectives. Finally, policy-conditioned monitoring should be integrated with planners, safety filters, or runtime-assurance mechanisms to study whether its risk estimates can support effective closed-loop intervention.

\bibliographystyle{IEEEtran}
\bibliography{refs}

\end{document}